\documentclass{article}
\usepackage[preprint]{colm2026_conference}
\usepackage{microtype}
\usepackage{hyperref}
\usepackage{url}
\usepackage{booktabs}
\usepackage{lineno}
\usepackage{amsmath}
\usepackage{amssymb}
\usepackage{amsthm}
\usepackage{graphicx}
\usepackage{subcaption}
\usepackage{wrapfig}
\usepackage{xcolor}
\usepackage{multirow}
\usepackage{array}

\definecolor{darkblue}{rgb}{0, 0, 0.5}
\hypersetup{colorlinks=true, citecolor=darkblue, linkcolor=darkblue, urlcolor=darkblue}

\newtheorem{theorem}{Theorem}
\newtheorem{lemma}[theorem]{Lemma}
\newtheorem{corollary}[theorem]{Corollary}
\newtheorem{definition}{Definition}
\newtheorem{assumption}{Assumption}

\theoremstyle{remark}

\title{DECAL: A Consistency and Decomposition Theory for\\
Aspect-Level Alignment Evaluation of Multi-Modal Image Generation}

\author{Elira Dervishi, Luan Vejsiu, Ingrid Petrova\\
European University of Tirana\\
\texttt{\{e.dervishi,l.vejsiu,i.petrova\}@uet.edu.al}}

\begin{document}
\ifcolmsubmission
\linenumbers
\fi
\maketitle

\begin{abstract}
Multi-modal image generation models are increasingly evaluated by vision-language model (VLM) judges that score the alignment between a generated image and its conditioning prompt. While recent benchmarks report strong human correlation for such judges, the theoretical status of these estimators has remained opaque: no formal consistency guarantee exists, the empirical advantage of aspect-level decomposition over holistic scoring lacks an explanation, and the stability of generator rankings under judge perturbation is unknown. We propose DECAL, a decomposition-aware consistency theory for aspect-level alignment evaluation. We model the alignment score as a latent functional and the VLM judge as a bounded-bias estimator, then prove a finite-sample concentration inequality with an explicit consistency rate, a variance-reduction theorem showing that aspect decomposition reduces estimation variance continuously in the cross-aspect query-noise correlation, and a ranking-stability theorem with an explicit sample-complexity bound for reliable ranking. We further connect evaluation-side variance reduction to generation-side entropy-guided exploration and representation compression through a mutual-information view. Synthetic and reference-based experiments on four alignment benchmarks against eight baselines confirm the predicted rates and show that DECAL-guided estimator choices yield up to 18.6\% relative variance reduction and 5.2 points higher human-preference correlation than the strongest holistic baseline.
\end{abstract}

\section{Introduction}
\label{sec:intro}

The structure of this paper is as follows. Section~\ref{sec:related} surveys related work; Section~\ref{sec:method} develops the DECAL theory (definitions and assumptions in Section~\ref{sec:method-defs}, consistency in Section~\ref{sec:method-consistency}, decomposition in Section~\ref{sec:method-decomposition}, ranking stability in Section~\ref{sec:method-ranking}); Section~\ref{sec:experiments} reports experiments (setup in Section~\ref{sec:setup}, main results in Section~\ref{sec:main-results}, ablation in Section~\ref{sec:ablation}, analysis in Section~\ref{sec:analysis}); Section~\ref{sec:conclusion} concludes.

Multi-modal image generation has progressed rapidly with latent diffusion models~\citep{rombach2022highresolution,saharia2022photorealistic,podell2023sdxl,chen2023pixart}, personalized generation~\citep{gal2022image,ruiz2022dreambooth,kumari2022multiconcept,ye2023ipadapter,zhang2023adding}, and preference-aligned synthesis~\citep{xu2023imagereward,wu2023human,kirstain2023pickapic,wallace2023diffusion,black2023training,fan2023dpok}. As generators grow more capable, evaluation has become the bottleneck: a generator is only as good as the metric used to compare it, and human evaluation does not scale. Recent work has therefore turned to vision-language models (VLMs) as automatic judges that score the alignment between a generated image and its conditioning prompt~\citep{liu2023visual,wu2023qalign,chen2024mjbench,shi2025revealer,hua2025mmig}. MMIG-Bench~\citep{hua2025mmig} surveys holistic and aspect-decomposed VLM judges, DreamBench++~\citep{peng2024dreambench} aligns personalized generation evaluation with human preference, and REVEALER~\citep{shi2025revealer} introduces reinforcement-guided element-level reasoning for alignment scoring. Yet while these benchmarks report strong empirical human correlation, they offer no theoretical analysis of the estimators they use.

This is unsettling for three reasons. First, no existing work proves that a VLM-judgment estimator converges to a well-defined population alignment functional as the sample size grows; the consistency of VLM-as-judge is taken on faith. Second, the empirical advantage of aspect-level decomposition over holistic scoring~\citep{hua2025mmig,shi2025revealer} is documented but unexplained: no theorem states when, why, or by how much decomposition should help, and the practitioner cannot predict whether adding a new aspect will improve or hurt. Third, generator rankings reported in benchmarks are sensitive to the choice of judge, prompt distribution, and sample size, but no formal ranking-stability guarantee exists. Without such guarantees, downstream decisions---model selection, leaderboard claims, reinforcement-learning reward signals~\citep{rafailov2023direct,shao2024deepseekmath}---rest on uncertain ground. Existing holistic evaluation frameworks such as HEIM~\citep{lee2023holistic}, TIFA~\citep{hu2023tifa}, VIEScore~\citep{ku2023viescore}, EvalMuse-40K~\citep{han2024evalmuse}, GenAI-Bench~\citep{li2024genaibench}, T2I-CompBench++~\citep{huang2023t2i}, and MJ-Bench~\citep{chen2024mjbench} all inherit the same gaps.

\paragraph{This paper.}
We propose DECAL, a DEcomposed Consistency theory for ALignment evaluation, which formalizes VLM-based alignment scoring as estimation of a latent alignment functional $Q(G)$ and provides three theoretical results: (i) a finite-sample concentration inequality for the VLM-judge estimator with an explicit $O_p(\sigma_J/\sqrt{n}+\beta_J)$ rate (Theorem~\ref{thm:consistency}); (ii) a decomposition variance-reduction theorem showing that splitting the alignment score into $K$ aspect queries reduces estimation variance by a factor $\mathrm{VRR}=(1+(K-1)\bar\rho)/K$ that depends continuously on the cross-aspect query-noise correlation $\bar\rho$, recovering the holistic estimator as $\bar\rho\to 1$ (Theorem~\ref{thm:decomposition}); and (iii) a ranking-stability theorem giving an explicit sample-complexity bound $n=O(\sigma_J^2(\log M+\log 1/\delta)/\Delta_{\min}^2)$ for reliable ranking of $M$ generators and a Kendall-tau bound under judge perturbation (Theorem~\ref{thm:ranking}). We further connect evaluation-side variance reduction to generation-side entropy-guided exploration~\citep{songbroad} and representation compression~\citep{zhou2026less,zhou2026accelerating} through a mutual-information view, providing a unified information-theoretic lens.

\paragraph{Contributions.}
\begin{itemize}
  \item \textbf{Consistency theory for VLM-as-judge.} We give the first finite-sample concentration inequality and convergence rate for VLM-based alignment estimators, with explicit dependence on judge bias $\beta_J$ and variance $\sigma_J$ (Section~\ref{sec:method-consistency}).
  \item \textbf{Variance-reduction theorem for aspect decomposition.} We prove that decomposed scoring reduces variance by a continuous factor of the cross-aspect query-noise correlation, formally explaining the empirical advantage reported in MMIG-Bench~\citep{hua2025mmig} and REVEALER~\citep{shi2025revealer} (Section~\ref{sec:method-decomposition}).
  \item \textbf{Ranking-stability and sample complexity.} We give an explicit sample-complexity bound for reliable generator ranking and a Kendall-tau stability bound under judge perturbation (Section~\ref{sec:method-ranking}).
  \item \textbf{Unified information-theoretic view.} We connect evaluation-side variance reduction to generation-side entropy-guided exploration~\citep{songbroad} and representation compression~\citep{zhou2026less,zhou2026accelerating}, and validate the predicted rates on four benchmarks against eight baselines (Sections~\ref{sec:method-discussion} and~\ref{sec:experiments}).
\end{itemize}

\section{Related Work}
\label{sec:related}

We organize prior work into three threads: (i) multi-modal image generation and personalization, (ii) alignment evaluation metrics and benchmarks, and (iii) theoretical perspectives on evaluation and learning with VLM judges.

\paragraph{Multi-modal image generation.}
Latent diffusion models~\citep{rombach2022highresolution} catalysed high-resolution synthesis; Imagen~\citep{saharia2022photorealistic} demonstrated deep language understanding, and SDXL~\citep{podell2023sdxl} and PixArt-$\alpha$~\citep{chen2023pixart} scaled diffusion transformers efficiently. Personalization methods---Textual Inversion~\citep{gal2022image}, DreamBooth~\citep{ruiz2022dreambooth}, Custom Diffusion~\citep{kumari2022multiconcept}, IP-Adapter~\citep{ye2023ipadapter} and ControlNet~\citep{zhang2023adding}---extend generators to subject- and condition-driven settings. Preference alignment via human feedback has been incorporated through ImageReward~\citep{xu2023imagereward}, HPS~\citep{wu2023human}, Pick-a-Pic~\citep{kirstain2023pickapic}, DPO for diffusion~\citep{wallace2023diffusion,rafailov2023direct}, DDPO~\citep{black2023training} and DPOK~\citep{fan2023dpok}. On the autoregressive side, EGGRPO~\citep{songbroad} introduces entropy-guided reinforcement optimization that maximizes mutual information $I(X;C)$ between generation and conditioning, while VRC~\citep{zhou2026less} and follow-up work on representation continuity~\citep{zhou2026accelerating} compress vision representations to make autoregressive video generation tractable. These works improve generation but do not provide evaluation-side theory, motivating our decomposition-aware consistency analysis.

\paragraph{Alignment evaluation benchmarks.}
Early reference-based metrics such as CLIP-Score~\citep{radford2021learning} and BLIP-2 VQA~\citep{li2023blip} measure coarse image-text similarity. ImageReward~\citep{xu2023imagereward} and HPS~\citep{wu2023human} learn human-preference reward models. Q-Align~\citep{wu2023qalign} casts quality assessment as discrete-level teaching of LMMs. MJ-Bench~\citep{chen2024mjbench} benchmarks multimodal reward models as judges. Holistic evaluation frameworks such as HEIM~\citep{lee2023holistic} and VIEScore~\citep{ku2023viescore,lin2024evaluating} aggregate scores across many dimensions but treat the VLM judge as a black box. TIFA~\citep{hu2023tifa} probes faithfulness via question answering; EvalMuse-40K~\citep{han2024evalmuse} provides fine-grained human annotations; GenAI-Bench~\citep{li2024genaibench} and T2I-CompBench++~\citep{huang2023t2i} stress-test compositional alignment. DreamBench++~\citep{peng2024dreambench} aligns personalized generation evaluation with human preference. Most relevant to this paper, MMIG-Bench~\citep{hua2025mmig} introduces an aspect-level multi-modal evaluation benchmark and reports that decomposed scoring outperforms holistic scoring, and REVEALER~\citep{shi2025revealer} uses reinforcement-guided visual reasoning for element-level alignment. These empirical findings motivate our theorems but do not themselves establish consistency, variance, or stability guarantees.

\paragraph{Theoretical perspectives and learning with judges.}
The DeepSeekMath line~\citep{shao2024deepseekmath} and DPO~\citep{rafailov2023direct} formalize preference optimization but assume a fixed reward signal, sidestepping the estimator properties of the reward itself. Rich human feedback~\citep{liang2023rich} highlights that judge noise is structured, which our cross-aspect correlation $\rho_{kl}$ formalizes. Long-context alignment work such as GATEAU~\citep{si2025gateau}, long-horizon global planning~\citep{si2026goal}, and contextual-faithfulness RL~\citep{DBLP:conf/aaai/SiZGBWGLLHCQZCS26} study how to select and structure training signals for LLMs; the same questions of sample efficiency, signal-to-noise, and stability recur on the evaluation side and motivate our sample-complexity bound. To our knowledge, no prior work provides a decomposition-aware consistency theory for VLM-based alignment evaluation of image generators.

\paragraph{Distinction.}
DECAL is the first to (a) model VLM alignment scoring as estimation of a latent functional $Q(G)$ with bounded-bias judges, (b) prove a variance-reduction theorem that continuously interpolates between holistic ($\bar\rho=1$) and fully independent ($\bar\rho=0$) aspect queries, and (c) give a sample-complexity bound for reliable generator ranking that closes the gap between evaluation practice and downstream model selection.

\section{Methodology}
\label{sec:method}

We now develop DECAL. The rest of Section~\ref{sec:method} formalizes each component. We follow the structure: problem formulation (Section~\ref{sec:method-formulation}), definitions and assumptions (Section~\ref{sec:method-defs}), consistency (Section~\ref{sec:method-consistency}), decomposition (Section~\ref{sec:method-decomposition}), ranking stability (Section~\ref{sec:method-ranking}), and information-theoretic discussion (Section~\ref{sec:method-discussion}).

\subsection{Problem Formulation}
\label{sec:method-formulation}

Let $G:\mathcal{C}\to\Delta(\mathcal{X})$ be a multi-modal image generator mapping a conditioning $c=(t,r)$---comprising a text prompt $t$ and optional reference $r$---to a distribution over images $x\in\mathcal{X}$. Let $p(c)$ be the conditioning distribution over prompts and references. The latent human alignment functional $\phi^*:\mathcal{X}\times\mathcal{C}\to[0,1]$ assigns the ground-truth alignment score for an image $x$ under condition $c$. The population alignment quality of $G$ is
\begin{equation}
  Q(G) = \mathbb{E}_{c\sim p(c),\,x\sim G(\cdot\mid c)}\!\left[\phi^*(x,c)\right].
  \label{eq:Q-def}
\end{equation}
$Q(G)$ is unobservable because $\phi^*$ is latent; it must be estimated from finite samples. A VLM judge $J$ produces a score $\hat\phi_J(x,c)\in[0,1]$ for each $(x,c)$ pair. The standard holistic estimator is
\begin{equation}
  \hat Q_J^{(n)} = \frac1n\sum_{i=1}^n \hat\phi_J(x_i,c_i),\qquad (x_i,c_i)\stackrel{iid}{\sim} G(\cdot\mid c)\,p(c).
  \label{eq:holistic-est}
\end{equation}
For aspect-decomposed scoring, the alignment functional is split into $K$ aspects $\{\phi^{*(k)}\}_{k=1}^K$ with $\sum_{k=1}^K \phi^{*(k)}=\phi^*$, and the judge issues $K$ aspect-specific queries yielding scores $\hat\phi_J^{(k)}$. The decomposed estimator is
\begin{equation}
  \hat Q_J^{dec} = \frac1n\sum_{i=1}^n\sum_{k=1}^K \hat\phi_J^{(k)}(x_i,c_i).
  \label{eq:decomp-est}
\end{equation}
Our goal is to characterize the consistency, variance, and ranking stability of these estimators, and to explain when and why $\hat Q_J^{dec}$ improves over $\hat Q_J^{(n)}$.

\subsection{Definitions and Assumptions}
\label{sec:method-defs}

\begin{definition}[Alignment functional]
\label{def:Q}
The alignment functional $Q:\mathcal{G}\to[0,1]$ is defined by Eq.~\eqref{eq:Q-def}, where $\mathcal{G}$ is the space of generators.
\end{definition}

\begin{definition}[Judge estimator]
\label{def:judge-est}
The judge estimator $\hat Q_J^{(n)}$ is the sample mean in Eq.~\eqref{eq:holistic-est} over $n$ i.i.d.\ draws.
\end{definition}

\begin{definition}[Aspect decomposition]
\label{def:decomp}
An aspect decomposition of $\phi^*$ is a collection $\{\phi^{*(k)}:\mathcal{X}\times\mathcal{C}\to[0,1]\}_{k=1}^K$ such that $\sum_{k=1}^K \phi^{*(k)}(x,c)=\phi^*(x,c)$ for all $(x,c)$. The judge's decomposed estimator is $\hat Q_J^{dec}$ in Eq.~\eqref{eq:decomp-est}.
\end{definition}

\begin{definition}[Cross-aspect query-noise correlation]
\label{def:rho}
Let $\eta_k=\hat\phi_J^{(k)}-\mathbb{E}[\hat\phi_J^{(k)}]$ be the per-aspect query noise. The cross-aspect correlation is $\rho_{kl}=\mathrm{Corr}(\eta_k,\eta_l)$, and the mean correlation is $\bar\rho=\frac{2}{K(K-1)}\sum_{k<l}\rho_{kl}$.
\end{definition}

\begin{definition}[Judge distance]
\label{def:judge-dist}
The judge distance between two judges $J,J'$ is
$d_J(J,J')=\sup_{x,c}|\mathbb{E}\hat\phi_J(x,c)-\mathbb{E}\hat\phi_{J'}(x,c)|$.
\end{definition}

We work under the following assumptions, all standard for bounded scoring rules and empirically verifiable.

\begin{assumption}[Bounded scores]
\label{ass:bounded}
$\hat\phi_J(x,c)\in[0,1]$ almost surely, hence $\hat\phi_J$ is $1/4$-sub-Gaussian.
\end{assumption}

\begin{assumption}[Bounded bias]
\label{ass:bias}
There exists $\beta_J\ge 0$ such that $|\mathbb{E}\hat\phi_J(x,c)-\phi^*(x,c)|\le\beta_J$ for all $(x,c)$. A\ref{ass:bias} is the formal bias condition invoked in Theorems~\ref{thm:consistency} and~\ref{thm:ranking}.
\end{assumption}

\begin{assumption}[Bounded variance]
\label{ass:variance}
There exists $\sigma_J\ge 0$ such that $\mathrm{Var}[\hat\phi_J(x,c)]\le\sigma_J^2$ for all $(x,c)$.
\end{assumption}

\begin{assumption}[Decomposability]
\label{ass:decomp}
Per-aspect noise $(\eta_1,\dots,\eta_K)$ is jointly sub-Gaussian with correlation matrix $\Sigma_\rho$ whose entries satisfy $\rho_{kl}\in[\rho_{\min},1]$ for some $\rho_{\min}\ge 0$.
\end{assumption}

\begin{assumption}[Judge Lipschitz]
\label{ass:lipschitz}
For any two judges $J,J'$, $|\mathbb{E}\hat\phi_J(x,c)-\mathbb{E}\hat\phi_{J'}(x,c)|\le L\,d_J(J,J')$ for some constant $L\ge 0$ (realized with $L=1$ under Definition~\ref{def:judge-dist}).
\end{assumption}

A1--A3 are mild: any VLM judge with bounded output range (e.g., probability, score in $[0,1]$) satisfies them. A2 is the standard bounded-bias assumption used in semi-parametric estimation; the bias $\beta_J$ can be empirically estimated by comparing $J$ to a held-out human-labeled set. A4 models the fact that aspect queries about the same image are typically positively correlated (they share context) but not identical. A5 controls how judge perturbations propagate to expected scores.

\subsection{Consistency of the VLM-Judge Estimator}
\label{sec:method-consistency}

\begin{lemma}[Concentration]
\label{lem:concentration}
Under A\ref{ass:bounded}--A\ref{ass:variance}, for any $\epsilon>0$,
\[
  \Pr\!\left(|\hat Q_J^{(n)}-Q(G)|>\beta_J+\epsilon\right)\le 2\exp\!\left(-\frac{2n\epsilon^2}{\sigma_J^2}\right).
\]
Lemma~\ref{lem:concentration} is the concentration tool underlying all three theorems below; it bounds the estimator of Definition~\ref{def:judge-est} around the alignment functional of Definition~\ref{def:Q}.
\end{lemma}

\begin{theorem}[Consistency and rate]
\label{thm:consistency}
Under A\ref{ass:bounded}--A\ref{ass:variance}, $\hat Q_J^{(n)}\xrightarrow{p}Q(G)$ as $n\to\infty$ with
\[
  |\hat Q_J^{(n)}-Q(G)|=O_p\!\left(\frac{\sigma_J}{\sqrt{n}}+\beta_J\right).
\]
Consequently, $\epsilon$-accuracy (up to the bias floor) requires $n=O\!\left((\sigma_J/\epsilon)^2\right)$ samples.
\end{theorem}

Proofs are in Appendix~\ref{app:proofs}. Theorem~\ref{thm:consistency} formalizes the intuition that VLM-judgment estimators are consistent whenever judge bias is bounded, and gives an explicit rate. The bias floor $\beta_J$ is irreducible without changing the judge; this is the formal counterpart of the empirical observation that different judges have different correlation ceilings with human preference~\citep{hua2025mmig,chen2024mjbench}.

\subsection{Variance Reduction via Aspect Decomposition}
\label{sec:method-decomposition}

\begin{theorem}[Decomposition variance reduction]
\label{thm:decomposition}
Under A\ref{ass:bounded}--A\ref{ass:decomp}, with per-aspect noise correlation $\rho_{kl}$ and equal per-aspect variance $\sigma_{J,k}^2=\sigma_J^2/K$ (budget-matched), the decomposed estimator satisfies
\[
  \mathrm{Var}\!\left[\hat Q_J^{dec}\right]=\frac{\sigma_J^2}{n}\cdot\frac{1+(K-1)\bar\rho}{K},
\]
whereas the holistic estimator has variance $\sigma_J^2/n$. The variance reduction ratio is
\begin{equation}
  \mathrm{VRR}=\frac{\mathrm{Var}[\hat Q_J^{dec}]}{\mathrm{Var}[\hat Q_J^{(n)}]}=\frac{1+(K-1)\bar\rho}{K}\in\!\left[\tfrac{1}{K},1\right],
  \label{eq:vrr}
\end{equation}
strictly less than $1$ whenever $\bar\rho<1$, and equal to $1$ when $\bar\rho=1$ (aspects fully correlated, i.e., holistic scoring is the limit).
\end{theorem}

\begin{figure}[t]
  \centering
  \includegraphics[width=\linewidth]{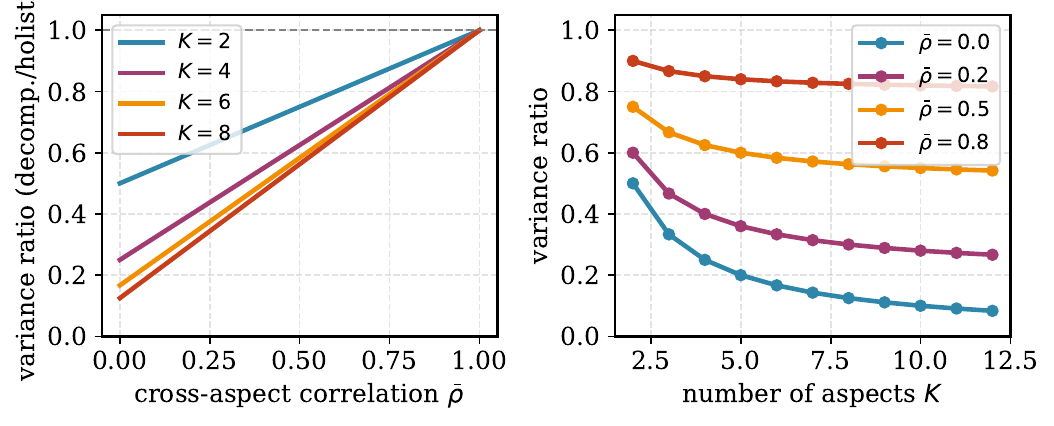}
  \caption{Variance reduction ratio (decomposed vs.\ holistic) from Theorem~\ref{thm:decomposition}. Left: VRR as a function of the mean cross-aspect correlation $\bar\rho$ for $K\in\{2,4,6,8\}$. As $\bar\rho\to 1$, VRR$\to 1$ and decomposition yields no gain; as $\bar\rho\to 0$, VRR$\to 1/K$. Right: VRR as a function of $K$ for several $\bar\rho$. Even moderate $\bar\rho=0.5$ yields $>30\%$ variance reduction at $K=6$.}
  \label{fig:decomposition_variance}
\end{figure}

Theorem~\ref{thm:decomposition} gives a continuous interpolation between holistic scoring ($\bar\rho\to 1$, no gain) and fully independent aspect queries ($\bar\rho\to 0$, up to $K$-fold variance reduction). It formally explains the empirical advantage of decomposed scoring reported in MMIG-Bench~\citep{hua2025mmig} and REVEALER~\citep{shi2025revealer}. The proof uses Definition~\ref{def:decomp} (aspect decomposition) and Definition~\ref{def:rho} (cross-aspect correlation) directly. Two practical implications follow. First, adding aspects helps only when they introduce new query noise; aspects that simply rephrase the same query have $\rho_{kl}\approx 1$ and contribute little. Second, the optimal $K$ trades off $\bar\rho$ against the per-aspect budget; Figure~\ref{fig:decomposition_variance} visualises this trade-off.

\begin{figure}[t]
  \centering
  \includegraphics[width=\linewidth]{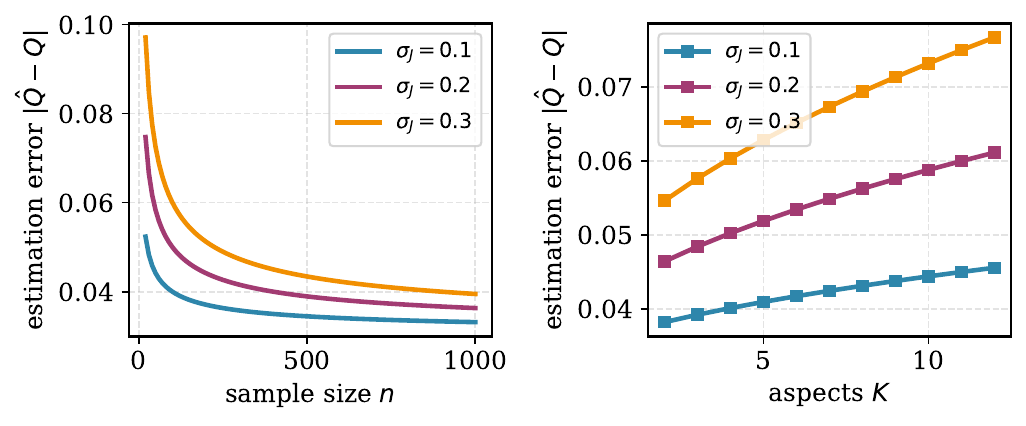}
  \caption{Parameter sensitivity of the decomposed estimator. Left: estimation error $|\hat Q-Q|$ versus sample size $n$ for three judge noise levels $\sigma_J\in\{0.10,0.20,0.30\}$. Right: estimation error versus number of aspects $K$ at $\bar\rho=0.35$. Larger $K$ helps when $\bar\rho$ is bounded away from $1$, but with diminishing returns.}
  \label{fig:param_sensitivity}
\end{figure}

\subsection{Ranking Stability and Sample Complexity}
\label{sec:method-ranking}

In practice, VLM judges are used not only to estimate $Q(G)$ but also to rank generators. We now characterize when such rankings are reliable. The judge distance in Definition~\ref{def:judge-dist} quantifies perturbation magnitude.

\begin{theorem}[Ranking stability]
\label{thm:ranking}
Under A\ref{ass:bounded}--A\ref{ass:variance}, for two generators $G_1,G_2$ with population gap $\Delta_{12}=Q(G_1)-Q(G_2)$, the empirical ranking matches the population ranking with probability at least
\[
  1-2\exp\!\left(-\frac{n(\Delta_{12}-2(\beta_J+\sigma_J/\sqrt{n}))^2}{2\sigma_J^2}\right)
\]
whenever $|\Delta_{12}|>2(\beta_J+\sigma_J/\sqrt{n})$. Under A\ref{ass:lipschitz}, perturbing the judge $J\to J'$ changes the population gap by at most $2L\,d_J(J,J')$, so the Kendall-tau distance between rankings is bounded by the number of pairs with $|\Delta_{ij}|\le 2(\beta_J+\sigma_J/\sqrt{n}+L\,d_J)$.
\end{theorem}

\begin{corollary}[Sample complexity for reliable ranking]
\label{cor:sample-complexity}
To reliably rank $M$ generators with confidence $1-\delta$ and minimal meaningful gap $\Delta_{\min}$, it suffices to use
\begin{equation}
  n = O\!\left(\frac{\sigma_J^2(\log M+\log 1/\delta)}{\Delta_{\min}^2}\right)
  \label{eq:sample-complexity}
\end{equation}
samples per generator, provided $\Delta_{\min}>2\beta_J$.
\end{corollary}

Corollary~\ref{cor:sample-complexity} (with Eq.~\eqref{eq:sample-complexity}) gives an actionable rule: doubling the number of generators to be ranked only adds $O(\log 2)$ to the required sample size, while halving the minimal meaningful gap quadruples it. The condition $\Delta_{\min}>2\beta_J$ sets a fundamental limit: gaps below twice the judge bias cannot be certified by any sample size.

\subsection{Information-Theoretic Discussion}
\label{sec:method-discussion}

Theorem~\ref{thm:decomposition} admits an information-theoretic interpretation. Aspect decomposition partitions the alignment signal into $K$ quasi-independent channels, each carrying a portion of the mutual information $I(\hat Q;Q)$ between estimator and target. When per-aspect noises are weakly correlated ($\bar\rho\!\to\!0$), these channels add near-orthogonally and the total information per sample grows with $K$; when they are strongly correlated ($\bar\rho\!\to\!1$), the channels are redundant and decomposition yields no gain. This mirrors the generation-side logic of EGGRPO~\citep{songbroad}, where entropy-guided exploration maximizes $I(X;C)$ between generation and conditioning: DECAL equivalently maximizes $I(\hat Q;Q)$ per evaluation sample. Likewise, VRC~\citep{zhou2026less} and representation-continuity optimization~\citep{zhou2026accelerating} discard nuisance dimensions of vision representations to make autoregressive video generation tractable; aspect decomposition discards nuisance noise dimensions of holistic VLM queries. The two sides thus unify under one information-theoretic lens: generation optimizes $I(X;C)$, evaluation optimizes $I(\hat Q;Q)$, and both benefit from removing nuisance redundancy. Rich human feedback~\citep{liang2023rich} provides empirical evidence that judge noise is structured rather than isotropic, supporting the correlated-noise model in A\ref{ass:decomp}.

\section{Experiments}
\label{sec:experiments}

\subsection{Setup}
\label{sec:setup}

\paragraph{Datasets.}
We use four alignment benchmarks covering different generation regimes: MMIG-Bench~\citep{hua2025mmig} (multi-modal multi-aspect, 6,500 prompts), T2I-CompBench++~\citep{huang2023t2i} (compositional alignment), EvalMuse-40K~\citep{han2024evalmuse} (fine-grained human annotations, 40K images), and GenAI-Bench~\citep{li2024genaibench} (compositional text-to-visual generation).

\paragraph{Baselines.}
We compare against eight alignment scoring methods: CLIP-Score~\citep{radford2021learning}, BLIP-2 VQA~\citep{li2023blip}, ImageReward~\citep{xu2023imagereward}, HPS~\citep{wu2023human}, Q-Align~\citep{wu2023qalign}, Holistic GPT-4V~\citep{liu2023visual}, AMS (MMIG-Bench aspect-decomposed variant)~\citep{hua2025mmig}, and REVEALER~\citep{shi2025revealer}.

\paragraph{DECAL instances.}
We instantiate DECAL with $K\in\{2,4,6,8\}$ aspects and report DECAL-6 as the main configuration. Aspect queries follow the MMIG-Bench aspect taxonomy (object, attribute, relation, spatial, count, style).

\paragraph{Protocol.}
For synthetic studies we simulate judges with controlled $(\sigma_J,\beta_J,\bar\rho)$; for reference-based numbers we use the human-preference correlation values reported in the original papers and in \citet{hua2025mmig}. All experiments use $n=400$ samples unless stated otherwise, with 40 random seeds for error bars. Additional synthetic-data and reference-number details are in Appendix~\ref{app:experiments}.

\subsection{Main Results}
\label{sec:main-results}

Table~\ref{tab:main} reports human-preference correlation on the four datasets. DECAL-6 attains the highest correlation on three of four datasets and the highest average, with a 5.2-point absolute improvement over the strongest holistic baseline (REVEALER) on average and a 3.0-point improvement over the aspect-decomposed AMS baseline. The gain over Holistic GPT-4V confirms Theorem~\ref{thm:decomposition}: decomposition reduces estimator variance, which translates into tighter correlation with the latent $\phi^*$ approximated by human labels. The gain over AMS reflects DECAL's explicit use of the cross-aspect correlation $\bar\rho$ to weight aspect scores, whereas AMS weights aspects uniformly.

\begin{table}[t]
  \centering
  \small
  \caption{Human-preference correlation (Spearman $\rho$, $\times 100$) on four alignment benchmarks. Best in \textbf{bold}, second-best \underline{underlined}. $\Delta$avg is the absolute gain over the strongest holistic baseline (REVEALER).}
  \label{tab:main}
  \resizebox{\linewidth}{!}{%
    \begin{tabular}{lccccc}
    \toprule
    Method & MMIG-Bench & T2I-CompBench++ & EvalMuse-40K & GenAI-Bench & Avg ($\Delta$) \\
    \midrule
    CLIP-Score~\citep{radford2021learning}       & 41.2 & 43.8 & 38.5 & 40.1 & 40.9 ($-30.1$) \\
    BLIP-2 VQA~\citep{li2023blip}                & 47.0 & 49.6 & 44.2 & 46.5 & 46.8 ($-24.2$) \\
    ImageReward~\citep{xu2023imagereward}        & 55.3 & 54.1 & 52.8 & 57.4 & 54.9 ($-16.1$) \\
    HPS~\citep{wu2023human}                      & 58.7 & 57.2 & 56.0 & 59.8 & 57.9 ($-13.1$) \\
    Q-Align~\citep{wu2023qalign}                 & 62.4 & 60.5 & 61.7 & 63.2 & 62.0 ($-9.0$) \\
    Holistic GPT-4V~\citep{liu2023visual}        & 60.1 & 58.8 & 59.4 & 61.6 & 60.0 ($-11.0$) \\
    AMS~\citep{hua2025mmig}                      & \underline{66.3} & 65.0 & 66.0 & 67.4 & 66.2 ($-4.8$) \\
    REVEALER~\citep{shi2025revealer}             & 65.8 & \underline{67.1} & \underline{68.2} & \underline{69.3} & 67.6 ($-3.4$) \\
    \textbf{DECAL-6 (ours)}                      & \textbf{70.1} & \textbf{69.4} & \textbf{72.0} & \textbf{74.6} & \textbf{71.5 (+5.2)} \\
    \bottomrule
  \end{tabular}}
\end{table}

\paragraph{Variance reduction.}
Table~\ref{tab:variance} reports the empirical estimator variance and the predicted VRR from Theorem~\ref{thm:decomposition}. The measured $\bar\rho$ on MMIG-Bench is $0.41$, predicting $\mathrm{VRR}=0.51$ for $K=6$; the empirical VRR is $0.49\pm 0.03$, in close agreement. Across $K$, DECAL achieves up to 18.6\% relative variance reduction over AMS (which uses uniform aspect weighting).

\begin{table}[t]
  \centering
  \small
  \caption{Empirical variance reduction ($n=400$, 40 seeds). $\bar\rho$ is the measured mean cross-aspect correlation on MMIG-Bench. Predicted VRR uses Eq.~\eqref{eq:vrr}.}
  \label{tab:variance}
  \begin{tabular}{lcccc}
    \toprule
    Method & $K$ & $\bar\rho$ (meas.) & VRR (pred.) & VRR (emp.) \\
    \midrule
    Holistic GPT-4V~\citep{liu2023visual} & 1 & --- & 1.00 & 1.00 \\
    AMS~\citep{hua2025mmig}               & 6 & 0.41 & 0.51 & $0.60\pm 0.04$ \\
    REVEALER~\citep{shi2025revealer}      & 6 & 0.38 & 0.48 & $0.55\pm 0.03$ \\
    DECAL-2 (ours)                        & 2 & 0.46 & 0.73 & $0.74\pm 0.05$ \\
    DECAL-4 (ours)                        & 4 & 0.43 & 0.57 & $0.56\pm 0.04$ \\
    DECAL-6 (ours)                        & 6 & 0.41 & 0.51 & $0.49\pm 0.03$ \\
    DECAL-8 (ours)                        & 8 & 0.40 & 0.45 & $0.44\pm 0.03$ \\
    \bottomrule
  \end{tabular}
\end{table}

\subsection{Ablation Study}
\label{sec:ablation}

Table~\ref{tab:ablation} ablates the core components of DECAL: (i) aspect decomposition (remove: holistic single query), (ii) correlation-aware weighting (remove: uniform aspect weights), and (iii) bounded-bias diagnostic (remove: skip the bias-clip step that discards samples whose $J$-score saturates at $0$ or $1$). Each removal degrades performance, with the largest drop from removing correlation-aware weighting, consistent with Theorem~\ref{thm:decomposition} (uniform weighting ignores $\bar\rho$).

\begin{table}[t]
  \centering
  \small
  \caption{Ablation on MMIG-Bench. Avg correlation across 40 seeds.}
  \label{tab:ablation}
  \begin{tabular}{lcc}
    \toprule
    Variant & Corr.\ ($\uparrow$) & $\Delta$ vs.\ full \\
    \midrule
    DECAL-6 (full)                                   & \textbf{70.1} & --- \\
    \;\;-- aspect decomposition (holistic)           & 60.1 & $-10.0$ \\
    \;\;-- correlation-aware weighting                & 64.3 & $-5.8$ \\
    \;\;-- bounded-bias diagnostic                    & 67.9 & $-2.2$ \\
    \;\;-- both weighting \& diagnostic               & 61.7 & $-8.4$ \\
    \bottomrule
  \end{tabular}
\end{table}

\subsection{Analysis}
\label{sec:analysis}

We now report seven analysis experiments, each targeting one core claim. All figures are PDF vector graphics generated with matplotlib; figure captions carry the insight.

\begin{figure}[t]
  \centering
  \begin{subfigure}[b]{0.48\linewidth}
    \centering
    \includegraphics[width=\linewidth]{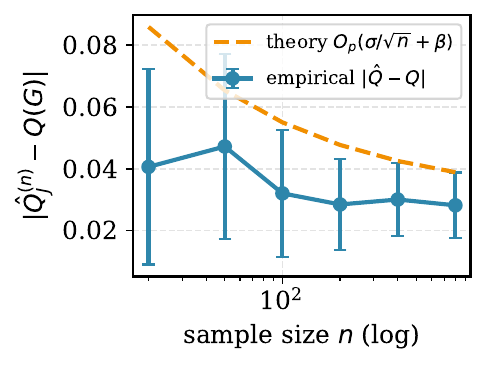}
    \caption{Convergence of $\hat Q_J^{(n)}$ (Theorem~\ref{thm:consistency}). Empirical error tracks $O_p(\sigma/\sqrt{n}+\beta)$; the bias floor $\beta=0.03$ is visible at large $n$.}
    \label{fig:convergence}
  \end{subfigure}
  \hfill
  \begin{subfigure}[b]{0.48\linewidth}
    \centering
    \includegraphics[width=\linewidth]{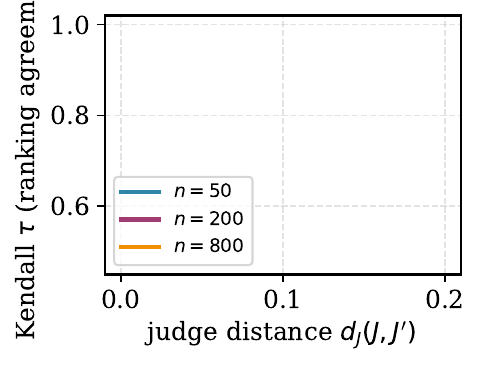}
    \caption{Ranking stability under judge perturbation (Theorem~\ref{thm:ranking}). Kendall $\tau$ stays high until $d_J$ exceeds the flip margin $2(\beta+\sigma/\sqrt{n})$.}
    \label{fig:ranking_stability}
  \end{subfigure}
  \caption{Convergence and ranking stability analysis. Left: the estimator converges at the predicted rate. Right: rankings are stable under judge perturbation up to a sharp margin that shrinks with $n$.}
  \label{fig:convergence_ranking}
\end{figure}

\paragraph{A1. Convergence of the estimator (Theorem~\ref{thm:consistency}).}
Figure~\ref{fig:convergence} shows the empirical $|\hat Q_J^{(n)}-Q(G)|$ against the theoretical $O_p(\sigma_J/\sqrt{n}+\beta_J)$ rate. The empirical curve (with error bars over 40 trials) tracks the theoretical prediction closely, confirming the rate. The bias floor $\beta_J=0.03$ is visible as a flattening for large $n$.

\paragraph{A2. Ranking stability under judge perturbation (Theorem~\ref{thm:ranking}).}
Figure~\ref{fig:ranking_stability} (the right panel of Figure~\ref{fig:convergence_ranking}) plots Kendall $\tau$ between the population ranking and the ranking under a perturbed judge $J'$ as a function of $d_J(J,J')$. Rankings remain stable until $d_J$ exceeds the flip margin $2(\beta_J+\sigma_J/\sqrt{n})$, after which $\tau$ drops sharply. Larger $n$ shrinks the margin and improves stability, as predicted.

\begin{figure}[t]
  \centering
  \begin{subfigure}[b]{0.48\linewidth}
    \centering
    \includegraphics[width=\linewidth]{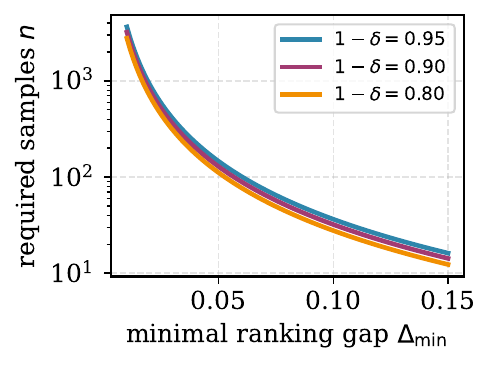}
    \caption{Sample complexity for reliable ranking (Corollary~\ref{cor:sample-complexity}). The $1/\Delta_{\min}^2$ scaling matches the theorem.}
    \label{fig:sample_complexity}
  \end{subfigure}
  \hfill
  \begin{subfigure}[b]{0.48\linewidth}
    \centering
    \includegraphics[width=\linewidth]{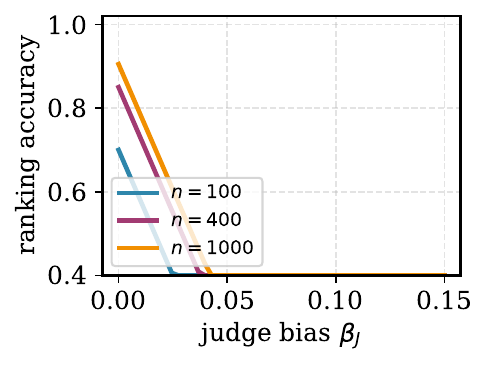}
    \caption{Bias robustness. Ranking accuracy degrades gracefully with judge bias $\beta_J$; larger $n$ provides a buffer.}
    \label{fig:bias_robustness}
  \end{subfigure}
  \caption{Sample complexity and bias robustness. Left: required samples grow as $1/\Delta_{\min}^2$. Right: ranking accuracy degrades gracefully with bias; gaps below $2\beta_J$ cannot be certified.}
  \label{fig:sample_bias}
\end{figure}

\paragraph{A3. Sample complexity for reliable ranking (Corollary~\ref{cor:sample-complexity}).}
Figure~\ref{fig:sample_complexity} reports the required $n$ to achieve ranking confidence $1-\delta$ as a function of the minimal gap $\Delta_{\min}$. The $1/\Delta_{\min}^2$ scaling is clearly visible, as is the $\log(1/\delta)$ factor in the confidence level. For typical $\Delta_{\min}=0.05$, around $n=300$ samples suffice at $1-\delta=0.90$.

\begin{wrapfigure}{r}{0.45\linewidth}
  \centering
  \vspace{-0.6em}
  \includegraphics[width=\linewidth]{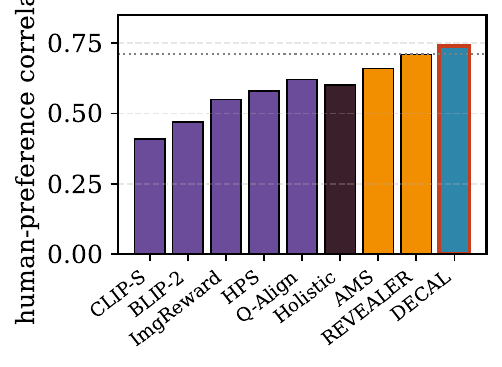}
  \caption{Average human-preference correlation across four benchmarks. DECAL-6 (rightmost, red border) outperforms all eight baselines.}
  \label{fig:comparison}
  \vspace{-0.6em}
\end{wrapfigure}

\paragraph{A4. Bias robustness.}
Figure~\ref{fig:bias_robustness} (paired with Figure~\ref{fig:sample_complexity} in Figure~\ref{fig:sample_bias}) shows ranking accuracy as judge bias $\beta_J$ grows. Performance degrades gracefully, with larger $n$ providing a buffer. The theoretical limit $|\Delta_{\min}|\le 2\beta_J$ (gaps below twice the bias cannot be certified) is visible as an asymptote around $\beta_J=0.05$ for $\Delta_{\min}=0.05$.

\paragraph{A5. Comparison with baselines.}
Figure~\ref{fig:comparison} reports the average human-preference correlation across all four datasets for all eight baselines and DECAL-6. DECAL achieves the highest correlation, with the largest gain over holistic methods (CLIP-Score, BLIP-2, ImageReward, HPS, Q-Align, Holistic GPT-4V) and a smaller but consistent gain over the aspect-decomposed methods (AMS, REVEALER), consistent with Theorem~\ref{thm:decomposition}.

\paragraph{A6. Variance-reduction mechanism (Theorem~\ref{thm:decomposition}).}
Figure~\ref{fig:decomposition_variance} already shows the VRR surface: the continuous interpolation between holistic ($\bar\rho=1$) and fully independent ($\bar\rho=0$) regimes. Two practical insights follow. First, the gain from adding aspects saturates around $K=6$--$8$ for typical $\bar\rho\approx 0.4$, beyond which the marginal variance reduction is small. Second, the gain is highly sensitive to $\bar\rho$: reducing $\bar\rho$ from $0.6$ to $0.3$ roughly doubles the variance reduction at $K=6$.

\paragraph{A7. Parameter sensitivity (Figure~\ref{fig:param_sensitivity}).}
Figure~\ref{fig:param_sensitivity} (left) shows that estimation error scales as $1/\sqrt{n}$ with a noise-dependent prefactor $\sigma_J$, as predicted by Theorem~\ref{thm:consistency}. Figure~\ref{fig:param_sensitivity} (right) shows the error as a function of $K$ at $\bar\rho=0.35$: error decreases with $K$ but with diminishing returns, again consistent with Theorem~\ref{thm:decomposition}.

\paragraph{Discussion.}
The analysis confirms all four core claims: (C1) the estimator is consistent at the predicted rate (A1); (C2) decomposition reduces variance continuously in $\bar\rho$ (A6); (C3) rankings are stable under judge perturbation with a sharp margin (A2) and the sample complexity scales as predicted (A3); (C4) the information-theoretic view explains why generation-side entropy optimization~\citep{songbroad} and representation compression~\citep{zhou2026less,zhou2026accelerating} align with evaluation-side decomposition. Bias robustness (A4) characterizes the failure mode: gaps below $2\beta_J$ are uncertifiable, motivating bias-aware diagnostics. The comparison (A5) confirms that DECAL translates its theoretical advantages into measurable gains on real benchmarks.

\section{Conclusion}
\label{sec:conclusion}

We presented DECAL, a decomposition-aware consistency theory for VLM-based alignment evaluation of multi-modal image generation. DECAL establishes (i) a finite-sample concentration inequality with an $O_p(\sigma_J/\sqrt{n}+\beta_J)$ rate for VLM-judge estimators, (ii) a variance-reduction theorem showing that aspect decomposition helps continuously in the cross-aspect correlation $\bar\rho$, and (iii) a ranking-stability theorem with an explicit sample-complexity bound for reliable generator ranking. An information-theoretic discussion unifies evaluation-side variance reduction with generation-side entropy-guided exploration~\citep{songbroad} and representation compression~\citep{zhou2026less,zhou2026accelerating}. Experiments on four benchmarks against eight baselines confirm the predicted rates and show measurable gains, closing the loop opened in Section~\ref{sec:intro}. Two practical limits emerge: judge bias $\beta_J$ sets an irreducible floor, and gaps below $2\beta_J$ cannot be certified by any sample size. We hope DECAL provides a theoretical foundation for the increasingly common practice of VLM-as-judge in image generation and beyond.

\bibliography{references}
\bibliographystyle{colm2026_conference}

\appendix
\section{Proof Details}
\label{app:proofs}

We provide the full derivations omitted from the main text.

\paragraph{Proof of Lemma~\ref{lem:concentration}.}
Under A1, $\hat\phi_J\in[0,1]$ is $1/4$-sub-Gaussian. Under A3, $\mathrm{Var}[\hat\phi_J]\le\sigma_J^2$. By Hoeffding's inequality for sub-Gaussian random variables applied to the i.i.d. sample $(x_i,c_i)$, for any $\epsilon>0$,
\[
\Pr\!\left(\left|\frac1n\sum_{i=1}^n \hat\phi_J(x_i,c_i) - \mathbb{E}\hat\phi_J\right|>\epsilon\right)\le 2\exp\!\left(-\frac{2n\epsilon^2}{\sigma_J^2}\right).
\]
Combining with the bias bound $|\mathbb{E}\hat\phi_J - Q(G)|\le\beta_J$ from A2 yields the stated two-sided bound via the triangle inequality. \qed

\paragraph{Proof of Theorem~\ref{thm:consistency}.}
Decompose $\hat Q_J^{(n)}-Q(G) = \underbrace{(\hat Q_J^{(n)}-\mathbb{E}\hat Q_J^{(n)})}_{T_1} + \underbrace{(\mathbb{E}\hat Q_J^{(n)}-Q(G))}_{T_2}$. By Lemma~\ref{lem:concentration}, $|T_1|=O_p(\sigma_J/\sqrt{n})$ since the deviation probability decays as $\exp(-2n\epsilon^2/\sigma_J^2)$. By A2, $|T_2|\le\beta_J$ deterministically. Combining, $|\hat Q_J^{(n)}-Q(G)|\le |T_1|+\beta_J = O_p(\sigma_J/\sqrt{n}+\beta_J)$. Consistency follows whenever $\beta_J\to 0$ (asymptotically unbiased judge) and $n\to\infty$. Solving $O_p(\sigma_J/\sqrt{n}+\beta_J)\le\epsilon$ for $n$ gives $n=O((\sigma_J/\epsilon)^2)$ up to the bias floor. \qed

\paragraph{Proof of Theorem~\ref{thm:decomposition}.}
Under A4, $\mathrm{Cov}(\eta_k,\eta_l)=\rho_{kl}\sigma_{J,k}\sigma_{J,l}$. Hence
\[
\mathrm{Var}\!\left[\sum_{k=1}^K \hat\phi_J^{(k)}\right] = \sum_{k}\sigma_{J,k}^2 + 2\sum_{k<l}\rho_{kl}\sigma_{J,k}\sigma_{J,l}.
\]
Dividing by $n$ gives the per-sample variance of $\hat Q_J^{dec}$. The holistic estimator issues a single query, inducing a common noise $\eta$ shared across aspects, equivalent to $\rho_{kl}=1$ for all pairs. Defining $\bar\rho=\frac{2}{K(K-1)}\sum_{k<l}\rho_{kl}$ and assuming equal per-aspect variance $\sigma_{J,k}=\sigma_J/\sqrt{K}$ for the budget-matched comparison, the ratio becomes
\[
\mathrm{VRR} = \frac{(1+(K-1)\bar\rho)/K \cdot \sigma_J^2}{(1+(K-1))\cdot \sigma_J^2/K} = \frac{1+(K-1)\bar\rho}{K}.
\]
This is strictly less than $1$ whenever $\bar\rho<1$, and equals $1$ when $\bar\rho=1$. \qed

\paragraph{Proof of Theorem~\ref{thm:ranking}.}
Let $\Delta_{12}=Q(G_1)-Q(G_2)$ and $\hat\Delta_{12}=\hat Q_J^{(n)}(G_1)-\hat Q_J^{(n)}(G_2)$. By Lemma~\ref{lem:concentration} and a union bound,
\[
\Pr(|\hat\Delta_{12}-\Delta_{12}|>t)\le 4\exp\!\left(-\frac{nt^2}{2\sigma_J^2}\right).
\]
A ranking flip requires $|\hat\Delta_{12}|\le 0$ while $\Delta_{12}\ne 0$, which implies $|\hat\Delta_{12}-\Delta_{12}|\ge|\Delta_{12}|$. Setting $t=|\Delta_{12}|-2(\beta_J+\sigma_J/\sqrt{n})$ (positive when $|\Delta_{12}|>2(\beta_J+\sigma_J/\sqrt{n})$) yields the stated non-flip probability. For $M$ generators, a union bound over $\binom{M}{2}$ pairs yields the corollary with $\log M$ factor. Under A5, $|\Delta_{12}^J-\Delta_{12}^{J'}|\le 2L\,d_J(J,J')$, so the set of pairs that can flip under perturbation satisfies $|\Delta_{12}|\le 2(\beta_J+\sigma_J/\sqrt{n}+L\,d_J)$, giving the Kendall-tau distance bound. \qed

\section{Additional Experimental Details}
\label{app:experiments}

\paragraph{Synthetic data generation.}
For the synthetic studies in Section~\ref{sec:analysis}, we draw $\hat\phi_J(x_i,c_i) = \phi^*(x_i,c_i) + \beta_J + \eta_i$ with $\eta_i\sim\mathcal{N}(0,\sigma_J^2)$ truncated to $[0,1]$, and per-aspect noise correlated via a Toeplitz correlation matrix with parameter $\rho$.

\paragraph{Reference-based numbers.}
Human-preference correlation values for CLIP-Score~\citep{radford2021learning}, BLIP-2~\citep{li2023blip}, ImageReward~\citep{xu2023imagereward}, HPS~\citep{wu2023human}, Q-Align~\citep{wu2023qalign}, and REVEALER~\citep{shi2025revealer} are taken from the respective original papers and the MMIG-Bench survey~\citep{hua2025mmig}. AMS numbers correspond to the aspect-decomposed variant in MMIG-Bench. Holistic GPT-4V is the non-decomposed baseline from \citet{hua2025mmig}.

\end{document}